\documentclass[10pt,twocolumn,letterpaper]{article}

\usepackage[pagenumbers]{cvpr} 

\usepackage{colortbl}
\usepackage{booktabs,multirow,makecell}
\definecolor{headerblue}{HTML}{ECF4FF}
\definecolor{headergray}{HTML}{F2F2F2}

\usepackage{tcolorbox,titletoc}
\usepackage{xstring,catchfile}
\usepackage[accsupp]{axessibility}

\definecolor{cvprblue}{rgb}{0.21,0.49,0.74}
\usepackage[pagebackref,breaklinks,colorlinks,allcolors=cvprblue]{hyperref}

\usepackage{amsmath,amsfonts,bm}

\def\eqref#1{equation~\ref{#1}}

\def\1{\bm{1}}

\DeclareMathAlphabet{\mathsfit}{\encodingdefault}{\sfdefault}{m}{sl}
\SetMathAlphabet{\mathsfit}{bold}{\encodingdefault}{\sfdefault}{bx}{n}

\usepackage{makecell, graphicx, romannum, amssymb, amsmath, ccaption, setspace, algorithm, algpseudocode, enumitem, pifont, etoolbox, fontawesome5, longtable, array, arydshln, bbding}

\newcommand{\cmark}{\ding{51}}
\newcommand{\xmark}{\ding{55}}

\def\confName{CVPR}
\def\confYear{2027}

\title{A Dual Lens on Human Interaction:\protect\\Grounding Social Video Reasoning with Dense Gaze Dynamics}

\author{
Junho Kim$^{1}$\quad\quad
Leena Mathur$^{2}$\quad\quad
Houze Yang$^{1}$\\
Jeff Gustafson$^{1}$\quad\quad
Fiona Ryan$^{3}$\quad\quad
Sangmin Lee$^{4}$\addtocounter{footnote}{1}%
\thanks{Corresponding authors.}\quad\quad
James M. Rehg$^{1}$\footnotemark[2]
\\[1mm]
\small$^{1}$University of Illinois Urbana-Champaign\quad\quad
\small$^{2}$Carnegie Mellon University\\
\small$^{3}$University of California, Berkeley\quad\quad
\small$^{4}$Korea University
}

\begin{document}
\pagenumbering{arabic}
\maketitle
\begin{abstract}
Understanding social interactions requires connecting fine-grained perception of non-verbal cues with high-level social reasoning. Gaze is a particularly informative cue, grounding spoken references and indicating speaker and listener attention. However, existing gaze estimation models primarily focus on vision-based localization without supporting language-based social reasoning, while multimodal large language models (MLLMs) reason about social interactions without explicitly modeling continuous gaze dynamics. We introduce SocialDualis, a dual-representation framework that bridges the gap between dense gaze modeling and multimodal social reasoning: an MLLM captures the query and broader social context, while a dedicated gaze pathway conditioned on the MLLM's latent representation predicts continuous gaze dynamics from video. Through joint training with gaze and social QA supervision, the two pathways share contextual information while preserving their complementary roles. To train and evaluate gaze localization and temporal dynamics, we introduce DualisBench, a dataset of dense gaze annotations on 217K video frames of multi-person interactions. Experiments across DualisBench, gaze benchmarks, and broader social QA datasets demonstrate that SocialDualis achieves competitive gaze localization and gaze dynamic prediction, while improving performance on social reasoning tasks.

\end{abstract}
\

\section{Introduction}
\label{sec:intro}
Social interactions are expressed through a rich combination of verbal and nonverbal cues across multiple modalities. As humans, we naturally perceive fine-grained behaviors, such as gaze, gestures, and body posture, and interpret them in the context of broader social interactions. For example, we may infer who is being addressed in a conversation by considering both what is said and where each person is looking. Speakers often direct their gaze toward the person they are addressing, while listeners in turn orient their gaze toward the speaker as they begin to speak~\cite{kendon1967some}. Developing AI systems with similar perceptual and reasoning capabilities is important for enabling effective human-AI interaction \cite{lee2024towards, mathur-etal-2024-advancing}, particularly for embodied agents~\cite{dautenhahn2007socially,wu2023tidybot} and AR/VR assistants~\cite{yang2025socialmind,lee2025sensible}.

\begin{figure}[t]
\centering
\includegraphics[width=0.99\linewidth]{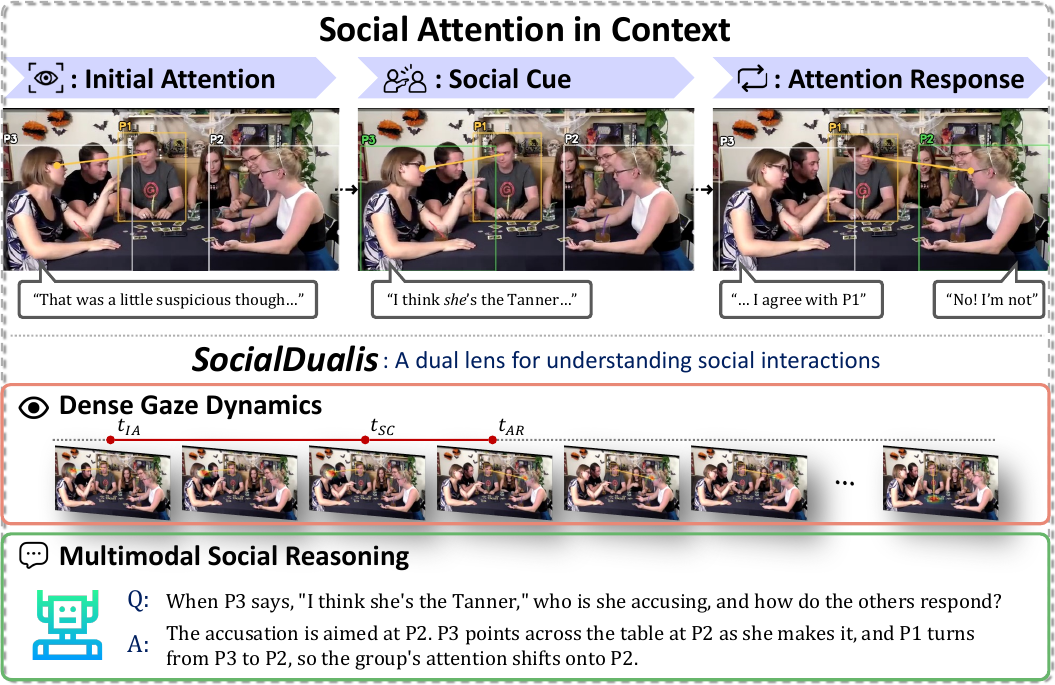}
\vspace{-4mm}
\caption{Understanding social interactions through two complementary views. Dense gaze modeling tracks how each person's attention changes over time, while multimodal social reasoning interprets the surrounding interaction and its social meaning.}
\vspace{-4mm}
\label{fig:teaser}
\end{figure}

While social meaning emerges from the interplay of these cues, current AI approaches to understanding them have largely evolved separately. Specialized visual perception models have enabled fine-grained estimation of nonverbal cues like gaze and gesture~\cite{ryan2025gaze,cao2025socialgesture,cao2026gaze}, but are focused on producing low-level perceptual predictions rather than interpreting their broader social meaning in context. Conversely, multimodal large language models (MLLMs)~\cite{bai2025qwen3,wang2025internvl3,team2026qwen3} have advanced visual-language reasoning, including in social question-answer (QA) domains~\cite{zadeh2019social,mathur2025social,mathur-etal-2026-social,xie2026socialomni}, but lack the ability to ground their answers in continuous, fine-grained estimates of nonverbal cues. These complementary limitations raise the challenge of connecting fine-grained nonverbal perception with higher-level social reasoning, allowing behavioral cues to inform social understanding while broader context guides their interpretation.

We investigate this challenge through \textit{gaze}, which provides a continuous, spatially grounded view of social attention, revealing how each person's attention shifts among people and objects as interactions unfold. Tracking these attention dynamics provides important cues for social reasoning, while understanding the broader interaction provides contextual information that can guide fine-grained gaze estimation. We therefore ask \textit{``How can we jointly track how each person's attention evolves throughout a video while interpreting the social meaning of their interactions?''} Addressing this question requires bridging the distinct representations and granularities of gaze and social QA supervision, allowing fine-grained perception and higher-level reasoning to mutually inform one another.

In this paper, we propose \textit{SocialDualis}, a modeling framework that applies a dual lens to interpreting social interactions. Our key idea, as illustrated in~\cref{fig:teaser}, is to model two complementary views of a social interaction: (\lowercase\expandafter{\romannumeral1}) fine-grained gaze dynamics that capture where each person's attention is directed and how it shifts over time, and (\lowercase\expandafter{\romannumeral2}) higher-level social context that supports reasoning about participants' intentions and interaction dynamics. At the core of \textit{SocialDualis}, an MLLM captures the evolving social context and supports multimodal reasoning about the interaction. Its latent representations further condition a dedicated gaze pathway that draws on a separate video encoder for fine-grained spatial information. Through joint training with dense gaze and social QA supervision, gaze learning also updates the reasoning backbone through the shared context, connecting the two pathways while preserving their complementary roles.

Alongside our modeling efforts, we introduce \textit{DualisBench}, a dataset and benchmark for dense gaze modeling in multi-person social interactions. Existing gaze benchmarks~\cite{recasens2015they, chong2020detecting,tomas2021goo,tafasca2023childplay} have primarily focused on frame-level gaze localization, with limited coverage of multi-person social interactions. In these settings, attention frequently shifts among participants and objects, requiring dense gaze supervision to capture temporal attention dynamics. To better capture these dynamics, we collect dense, person-specific human gaze annotations covering 217K video frames from diverse social interactions, providing fine-grained spatial supervision over time. We further develop an automated semantic enrichment pipeline that associates gaze points with temporally tracked targets, body regions, and social cues. Building on these annotations, \textit{DualisBench} evaluates gaze localization, attention shifts between and within targets, and future gaze prediction following observed social cues.

Through extensive experiments across diverse benchmarks and multiple MLLM backbones, we corroborate the effectiveness of \textit{SocialDualis} in jointly supporting dense gaze modeling and multimodal social reasoning. Our approach achieves competitive gaze localization while better capturing attention shifts and anticipating future gaze changes associated with social interactions, alongside strong performance on social reasoning benchmarks.

Our contributions are summarized as follows:
\begin{itemize}
    \item We introduce \textit{SocialDualis}, a dual-representation framework that connects dense gaze dynamics with multimodal social reasoning through shared contextual representations and joint supervision.
    \item We construct \textit{DualisBench} with dense human gaze annotations across 217K video frames and three complementary evaluation protocols for social attention dynamics.
    \item We demonstrate that \textit{SocialDualis} achieves competitive gaze localization, improves attention shift detection and future gaze prediction, and delivers strong social reasoning performance across diverse MLLM backbones.
\end{itemize}

\section{Related Works}
\subsection{Gaze Estimation and Social Attention}
\label{sec:related_gaze}
Gaze target estimation localizes where a person is looking, with benchmarks spanning images~\cite{recasens2015they}, videos~\cite{chong2020detecting,tafasca2023childplay}, and object-level targets~\cite{tomas2021goo}. Models have evolved from head--scene two-stream designs~\cite{lian2018believe,fang2021dual} to transformer architectures~\cite{tu2022end,tafasca2024sharingan,song2024vitgaze}, some of which process multiple people jointly~\cite{tu2022end,tafasca2024sharingan}. Gaze-LLE~\cite{ryan2025gaze} showed that a lightweight decoder on a frozen foundation encoder suffices, and subsequent methods further improve accuracy, efficiency, and applicability~\cite{wang2026enhancing,ye2026page,dai2026gazemoe,dai2025gazetarget360,cao2026gaze}. Other work identifies \textit{what} is attended~\cite{wang2022gatector,tafasca2024toward} or builds gaze estimation on MLLMs~\cite{mathew2025gazevlm,wang2025vl4gaze}. In social interactions, gaze also regulates turn-taking~\cite{kendon1967some,kendrick2023turn}, establishes joint attention~\cite{tomasello1986joint,moore2014joint}, and reflexively orients observers toward others' focus~\cite{friesen1998eyes,driver1999gaze,emery2000eyes}. Vision research has thus studied social gaze such as mutual gaze~\cite{marin2019laeo,guo2022mgtr}, shared attention~\cite{fan2018inferring,sumer2020attention}, and gaze communication~\cite{fan2019understanding}, while temporal models exploit video context~\cite{recasens2017following,chong2020detecting} and jointly predict gaze targets and social gaze labels~\cite{gupta2024mtgs}. Gaze anticipation, in turn, has been explored mainly in egocentric video~\cite{zhang2017deep,zhang2018anticipating,lai2023listen} and jointly with action anticipation~\cite{kuang2026sage}. However, these approaches largely estimate gaze frame by frame using per-frame head boxes or recognize predefined social gaze categories, leaving open how attention shifts and responds to others' behavior over time. \textit{SocialDualis} models dense, person-specific gaze dynamics from an initial head anchor, while \textit{DualisBench} offers a comprehensive evaluation of gaze localization and temporal attention dynamics.

\begin{figure*}[t]
\centering
\includegraphics[width=0.99\linewidth]{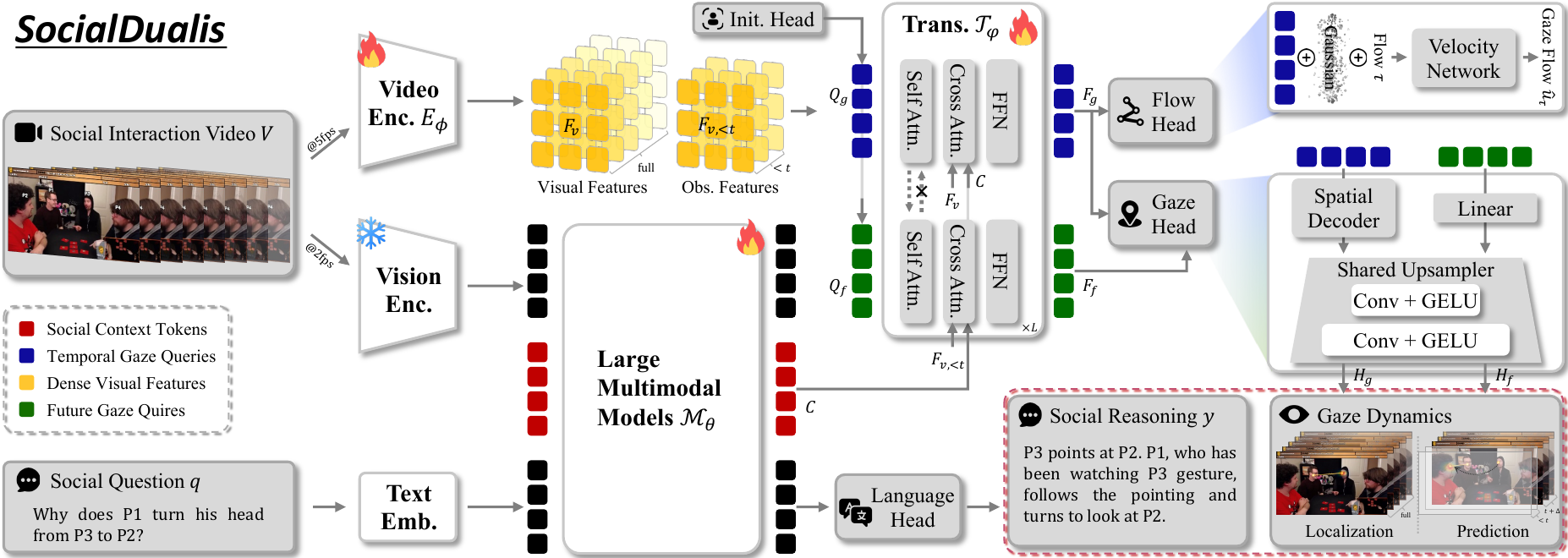}
\vspace{-3.5mm}
\caption{Overview of \textit{SocialDualis}. Shared social context connects dense gaze modeling with multimodal social reasoning, supporting person-specific gaze localization, future prediction, and social QA.}
\vspace{-1mm}
\label{fig:1}
\end{figure*}

\subsection{Multimodal Social Reasoning}
\label{sec:related_social}
With the rapid progress of MLLMs~\cite{bai2025qwen3,wang2025internvl3,team2026qwen3}, a growing body of benchmarks examines how well they understand human social interactions, ranging from social intelligence QA~\cite{zadeh2019social,guo2023desiq} and multi-party conversations~\cite{lee2024modeling,li2025towards,wang2025friends} to multi-agent theory of mind~\cite{shi2025muma} and grounded social reasoning~\cite{mathur2025social,niu2026read,kong2025siv,mathur-etal-2026-social,xie2026socialomni}. Human-centric models further specialize MLLMs for social understanding through large-scale instruction tuning and reinforcement learning~\cite{zhao2025humanomni,yang2025humanomniv2,qin2026humansense,ong2026omnisapiens}. As much of social meaning is conveyed nonverbally, recent studies also target cues such as gestures~\cite{cao2025socialgesture,li2025mimeqa}, and nonverbal interactions~\cite{wei2024nonverbal,kim2025speaking}. Gaze has been incorporated into MLLMs more explicitly through gaze-centric video QA~\cite{ilaslan2023gazevqa,peng2025eye}, attention regularization with egocentric gaze~\cite{pani2025gaze}, and prompting with externally estimated gaze~\cite{ye2026gazecot}, while GRASP~\cite{kim2026grasp} grounds social reasoning in participant-specific gaze and gesture events. GazeCoT~\cite{ye2026gazecot} incorporates externally estimated gaze through gaze-guided regions of interest in an agentic reasoning process. In these approaches, gaze serves as an input cue or a discrete event tied to selected questions, and the reasoning model is not trained to track each person's attention over time. \textit{SocialDualis} instead treats dense gaze dynamics as a learned output connected to the MLLM through shared context tokens, so that gaze supervision also shapes the representations used for social reasoning.

\section{\textit{SocialDualis}: Dual-Lens Modeling}
\label{sec:method}
\paragraph{Problem Setup.}
Given a video $V=\{v_t\}_{t=1}^{T}$ depicting a social interaction, our goal is to model both person-specific gaze dynamics and multimodal social reasoning. For gaze modeling, each person $p$ is specified by an initial head anchor $a_p=(x_p,y_p,t_p)$, where $(x_p,y_p)$ denotes the normalized head location at the first valid observation $t_p$. Given this initial anchor, the model estimates the person's gaze throughout the video. For social reasoning, given a question $q$ about the interaction, the model generates a textual answer $y$ based on the visual context.

\subsection{Dual Representations for Social Understanding}
\label{sec:dual_representations}
\paragraph{Overview.}
As illustrated in~\cref{fig:1}, \textit{SocialDualis} combines an MLLM $\mathcal{M}_{\theta}$ for multimodal social reasoning with a predictive video encoder $E_{\phi}$~\cite{mur2026v} for dense gaze modeling. The MLLM processes video at 2 fps to capture the broader social context, while the video encoder operates at 5 fps to preserve fine-grained spatiotemporal information. By processing dense visual features separately rather than feeding them directly into $\mathcal{M}_{\theta}$, we reduce the visual token burden on the MLLM while connecting the two components through shared contextual representations $C$. Within the gaze pathway, a Transformer $\mathcal{T}_{\varphi}$ integrates spatial and contextual information to form person-specific gaze representations. Task-specific heads produce dense gaze predictions and social QA answers, while joint learning connects both capabilities through the shared social context.

\vspace{-2mm}
\paragraph{Connecting Dense Perception \& Social Reasoning.}
Beyond generating answers to queries, $\mathcal{M}_{\theta}$ provides latent contextual representations that integrate visual evidence with ongoing social context. Analogous to latent-token visual reasoning~\cite{li2026latent}, we append $M$ learnable context tokens (\textit{i.e.,} $M$ special tokens $\subset\mathcal{V}$) after the visual tokens in the input sequence of $\mathcal{M}_{\theta}$ and extract their hidden states as:
\begin{equation}
C = [c_1,\ldots,c_M] \in \mathbb{R}^{M \times d_{\mathrm{L}}},
\label{eq:context}
\end{equation}
where $d_{\mathrm{L}}$ denotes the hidden dimension of $\mathcal{M}_{\theta}$. The gaze pathway accesses $C$ through cross-attention to incorporate interaction-level information into person-specific representations, while the MLLM retains its multimodal reasoning capabilities for social QA.

For dense gaze modeling, fine-grained spatial evidence is essential to capture how the visual scene evolves over time. We therefore extract dense spatiotemporal features $F_v=E_{\phi}(V)$, leveraging predictive visual representations~\cite{mur2026v} to preserve spatial structure and temporal dependencies across frames. These features capture the evolving spatial relationships among participants and potential gaze targets, providing localized visual evidence for person-specific gaze modeling. The gaze pathway combines $F_v$ with the shared social context $C$, which serves as a semantic prior to condition spatial representations on the surrounding interaction. In this way, \textit{SocialDualis} connects dense gaze modeling and multimodal social reasoning while maintaining their complementary representations.

\subsection{Social Context-Conditioned Gaze Dynamics}
\label{sec:gaze_dynamics}
\paragraph{Person-Specific Gaze Modeling.}
To model person-specific gaze dynamics, we construct gaze queries $Q_g$ that associate the dense visual representation $F_v$ with individuals across time. Each query is initialized by combining the initial head anchor with a positional embedding:
\begin{equation}
Q_g[p,t] = W_a a_p + {PE}_t,
\label{eq:qg}
\end{equation}
where $W_a$ projects the initial head anchor into the query space, and ${PE}_t$ encodes the temporal position. The anchor identifies whose gaze is being modeled, while the positional embedding specifies when the gaze is estimated. 
The gaze queries interact across temporal positions through self-attention and access the dense visual features $F_v$ and shared social context $C$ through cross-attention to form person-specific representations:
\begin{equation}
F_g[p,t] = \mathcal{T}_{\varphi}(Q_g, F_v, C),
\label{eq:observed_gaze_features}
\end{equation}
where $F_g$ denotes the resulting person-specific spatiotemporal representations. For spatial gaze localization, we combine $F_g$ with dense scene features $F_v$ and local visual features extracted from a fixed region around the initial head anchor. Spatial attention integrates these features, conditioned on the shared context $C$, to form person-specific spatial representations for gaze estimation.

\paragraph{Socially Guided Gaze Prediction.}
In social interactions, a person's attention is often influenced by the behavior of others (\textit{e.g.,} an action by one participant may trigger a gaze shift in another). Such changes depend not only on the person's current attention state but also on the surrounding social context. We therefore model future gaze as a context-conditioned state transition. Accordingly, we construct spatial queries $Q_f$ from the observed video history, separately encoded as $F_{v,<t}=E_{\phi}(V_{<t})$. Unlike $Q_g$, which incorporates the full video, $Q_f$ is initialized using observed visual features and the estimated current spatial state:
\begin{equation}
Q_f[p,t] = W_v F_{v,<t} + W_g G(a_p) + {PE}_f, 
\label{eq_qf}
\end{equation}
where $F_{v,<t}$ denotes observed video features, $G(a_p)$ provides a Gaussian spatial prior based on the initial head anchor, and ${PE}_f$ encodes spatial positions.

We concatenate $Q_g$ and $Q_f$ and process them through the shared $\mathcal{T}_{\varphi}$ with asymmetric self-attention, allowing $Q_g$ to attend to both groups while restricting $Q_f$ to its own, preventing access to full-video gaze queries. The future representations are obtained from the observed visual features and shared social context:
\begin{equation}
F_f[p,t] = \mathcal{T}_{\varphi}(Q_f[p,t], F_{v,<t}, C_{<t}),
\label{eq:future}
\end{equation}
where $F_f$ denotes the predicted person-specific spatial representations, capturing how each person's attention responds to observed social cues.

\subsection{Joint Learning for Heterogeneous Supervision}
\label{sec:joint_learning}
\paragraph{Task-Specific Heads.}
The learned representations are subsequently mapped to three task-specific prediction heads, as depicted in~\cref{fig:1}, supporting dense gaze estimation, temporal trajectory modeling, and multimodal social reasoning through joint supervision:
\begin{itemize}
    \item \textbf{Gaze Head:} $(F_g, F_v, C, a_p)\mapsto H_g$; $F_f \rightarrow H_f$. The gaze head combines person-specific representations with spatial visual features and social context to predict dense gaze heatmaps. The $F_f$ are mapped to future gaze heatmaps through shared spatial upsampling layers.

    \item \textbf{Flow Head:} $(F_g, x_{\tau}, \tau) \mapsto  \hat{u}_{\tau}$. The flow head models gaze trajectories through conditional flow matching, predicting a velocity field from an intermediate trajectory $x_{\tau}$ at flow time $\tau$. This provides trajectory-level supervision that complements the spatial gaze predictions.

    \item \textbf{Language Head:} $(V, q) \mapsto  y$. The MLLM's language head generates textual answers to social questions using its multimodal representations, including the shared contextual information $C$.
\end{itemize}

\paragraph{Joint Learning Objectives.}
To jointly learn dense gaze modeling and multimodal social reasoning, we optimize the task-specific heads using their respective supervision signals. For social QA, the language head is trained with an autoregressive CE loss $\mathcal{L}_{\mathrm{QA}}$. For gaze modeling, the gaze head predicts spatial heatmaps supervised by BCE $\mathcal{L}_{\mathrm{heat}}$, using Gaussian targets centered at annotated gaze points. The flow head further models temporal gaze trajectories through conditional flow matching~\cite{lipman2022flow}, learning to predict the velocity between Gaussian noise and annotated gaze trajectories with $\mathcal{L}_{\mathrm{flow}}$. Future gaze predictions are supervised with $\mathcal{L}_{\mathrm{future}}$, using Gaussian heatmap targets centered at the annotated gaze locations of the next state. We combine these supervision signals into a joint learning objective:
\begin{equation}
\mathcal{L} = \mathcal{L}_{\mathrm{QA}} + \lambda_g \mathcal{L}_{\mathrm{gaze}},
\label{eq:joint_objective}
\end{equation}
where $\mathcal{L}_{\mathrm{gaze}}$ combines the spatial heatmap, trajectory flow, and future gaze losses. During joint optimization, gaze supervision propagates through the shared context $C$ into the MLLM, connecting dense spatial learning with multimodal social reasoning while preserving their prediction objectives. Further architectural details are described in Supp.~\ref{supp:method_details}.

\section{\textit{DualisBench}: Data and Evaluation}
\label{sec:dualisbench}
\subsection{Dense Gaze Annotation}
\begin{figure}[t]
\centering
\includegraphics[width=0.99\linewidth]{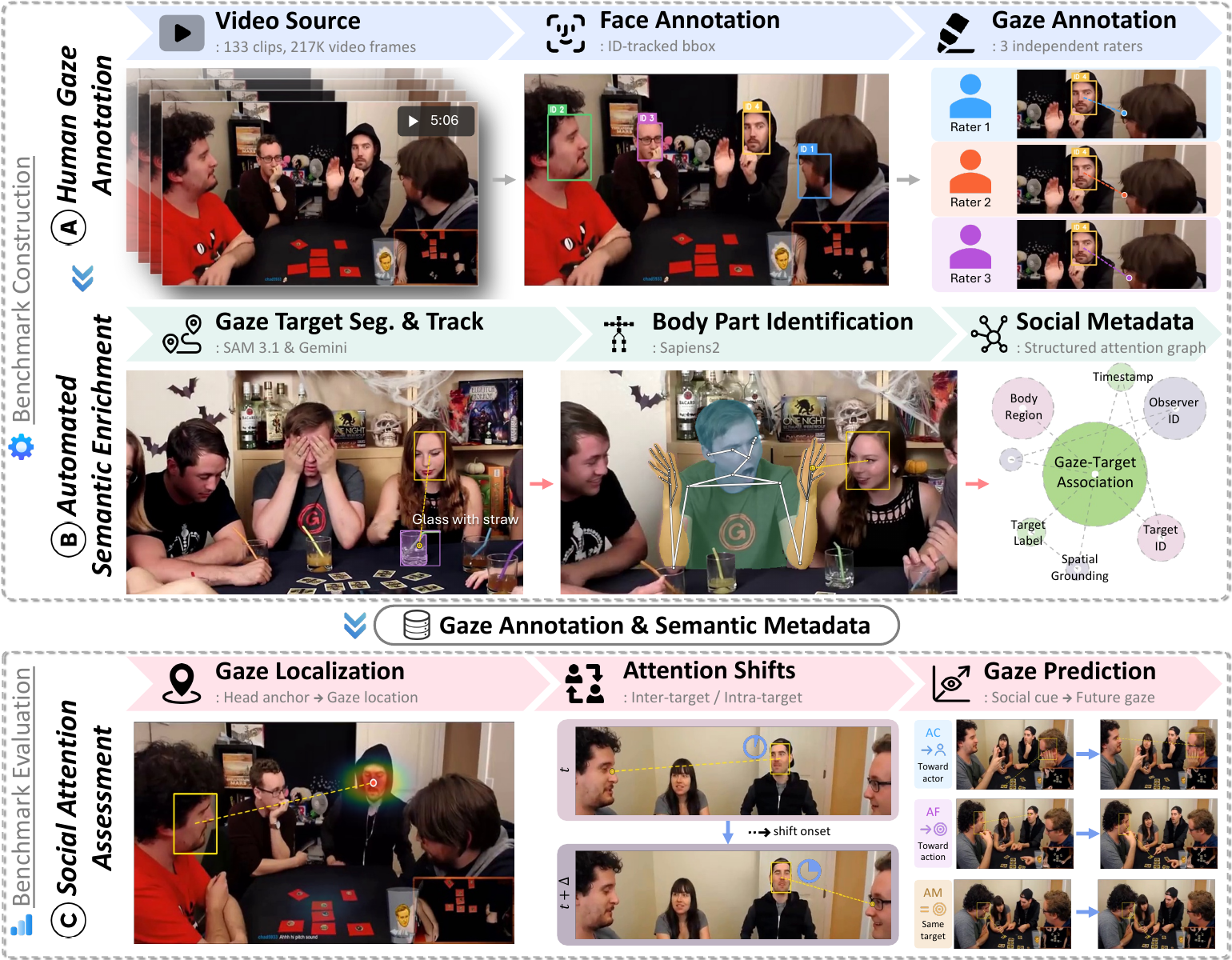}
\vspace{-3mm}
\caption{Overview of \textit{DualisBench}, from human gaze annotation and automated semantic enrichment to three social attention evaluation tasks.}
\vspace{-3mm}
\label{fig:attention_tasks}
\end{figure}

As illustrated in~\cref{fig:attention_tasks} (a), we construct \textit{DualisBench} from 133 multi-person interaction video clips~\cite{lai2023werewolf,kim2026grasp}, spanning diverse social settings such as tabletop games and everyday conversations. The videos contain frequent social interactions among multiple participants, totaling approximately 12.1 hours and 217K video frames sampled at 5 fps for dense gaze annotation.

\vspace{-2mm}
\paragraph{Human Gaze Annotation.}
We collect person-specific gaze annotations through a professional annotation service, following a structured annotation protocol. Each person is first identified by ID-consistent face bounding boxes across the video. Three independent annotators then examine each frame and mark the most likely gaze target for each person. Annotators follow a consistent set of guidelines to identify gaze targets in complex social scenes. Gaze points are placed within the visible regions of attended people or objects, avoiding ambiguous boundaries and occluding surfaces. When a person's eyes are not visible, annotators may infer the target from the surrounding context if sufficient visual evidence is available. For ambiguous cases involving nearby targets, annotators select the most likely target, while frames with insufficient evidence are marked with the corresponding uncertainty reason, distinguishing person-side visibility issues from cases where the attended target is not visible. The detailed interface and annotation protocol are presented in Supp.~\ref{supp:dualisbench_construction}.

\paragraph{Annotation Quality and Statistics.}
The annotations were reviewed by the annotation service's quality assurance team and our research team to ensure adherence to the guidelines. \textit{DualisBench} contains 385K face bounding boxes with gaze annotations and 884K human gaze points, including 194K boxes annotated by all three annotators. When all three annotators identify another person as the gaze target, they agree on the attended person in 84.7\% of cases. Each frame contains 3.2 people on average, and 62.1\% of gaze points target another person, reflecting the multi-person and socially directed nature of the interactions. 31\% of gaze observations exhibit a displacement exceeding 0.1 in normalized image coordinates over one second, highlighting the temporal dynamics of social attention. More details can be found in Supp.~\ref{supp:dualisbench_construction}.

\subsection{Benchmarking Social Attention Dynamics}
\label{sec:attention_benchmark}
To evaluate how social attention evolves throughout multi-person interactions, we establish three complementary tasks: gaze localization, attention shifts, and gaze prediction. While human-annotated gaze points provide spatial locations, understanding attention dynamics also requires identifying what each person attends to and how these targets relate to ongoing social interactions. We therefore enrich the gaze annotations with semantic target information and behavioral cues through an automated pipeline.

\begin{table*}[t]
\centering
\small
\setlength{\tabcolsep}{6.5pt}
\setlength{\aboverulesep}{0pt}\setlength{\belowrulesep}{0pt}
\caption{Gaze localization and shift detection results. Localization is evaluated on \textit{DualisBench}, VAT, GOO-Real, and ChildPlay. Shift precision (P), recall (R), and F1 are evaluated based on onset timing and destination-target matching. Gaze baselines use per-frame oracle head inputs, whereas \textit{SocialDualis} uses only an initial head anchor. \textit{B}, \textit{L}, and \textit{G} denote the base, large, and giant variants of our video encoder size, respectively.}
\label{tab:gaze}
\resizebox{0.9\linewidth}{!}{
\begin{tabular}{@{}l ccccc|ccc cc ccc@{}}
\Xhline{2\arrayrulewidth}
\multirow{3}{*}[-4pt]{Method}
& \multicolumn{5}{c|}{\textbf{Dualis-Bench (Ours)}}
& \multicolumn{8}{c}{\textbf{Existing Gaze Benchmarks}} \\
\cmidrule(l{4pt}r{4pt}){2-6}
\cmidrule(l{4pt}r{4pt}){7-14}
& \multicolumn{2}{c}{Localization}
& \multicolumn{3}{c|}{Attention Shifts}
& \multicolumn{3}{c}{VAT~\cite{chong2020detecting}}
& \multicolumn{2}{c}{GOO-Real~\cite{tomas2021goo}}
& \multicolumn{3}{c}{ChildPlay~\cite{tafasca2023childplay}} \\
\cmidrule(l{4pt}r{4pt}){2-3}
\cmidrule(l{4pt}r{4pt}){4-6}
\cmidrule(l{4pt}r{4pt}){7-9}
\cmidrule(l{4pt}r{4pt}){10-11}
\cmidrule(l{4pt}r{4pt}){12-14}
& L2$\downarrow$ & AUC$\uparrow$
& P$\uparrow$ & R$\uparrow$ & F1$\uparrow$
& L2$\downarrow$ & AUC$\uparrow$ & AP$_{\mathrm{I/O}}\uparrow$
& L2$\downarrow$ & AUC$\uparrow$
& L2$\downarrow$ & AUC$\uparrow$ & AP$_{\mathrm{I/O}}\uparrow$ \\
\hline

\multicolumn{14}{l}{\cellcolor{headergray}\textit{Gaze Baselines (Per-Frame Oracle Head Anchor)}} \\
Sharingan~\cite{tafasca2024sharingan}
& 0.204 & 0.944
& 0.320 & 0.183 & 0.233
& 0.104 & 0.967 & 0.899
& 0.176 & 0.916
& 0.117 & 0.968 & 0.988 \\
ViTGaze~\cite{song2024vitgaze}
& 0.205 & 0.945
& 0.337 & 0.172 & 0.227
& 0.106 & 0.967 & \underline{0.906}
& 0.190 & 0.880
& 0.120 & 0.968 & \underline{0.991} \\
GazeTarget360~\cite{dai2025gazetarget360}
& 0.205 & 0.970
& 0.319 & 0.168 & 0.220
& 0.102 & \textbf{0.978} & 0.887
& 0.163 & 0.932
& 0.112 & \underline{0.978} & \underline{0.991} \\
GazeMoE~\cite{dai2026gazemoe}
& 0.199 & 0.970
& 0.309 & 0.155 & 0.206
& \underline{0.096} & \textbf{0.978} & \textbf{0.915}
& 0.173 & 0.923
& 0.109 & \underline{0.978} & \textbf{0.992} \\
Gaze-LLE~\cite{ryan2025gaze}
& 0.186 & \textbf{0.974}
& 0.352 & 0.181 & 0.239
& 0.101 & \textbf{0.978} & 0.903
& 0.173 & 0.919
& \underline{0.108} & \textbf{0.979} & \textbf{0.992} \\
GazeAnywhere~\cite{cao2026gaze}
& 0.167 & 0.961
& 0.371 & 0.198 & 0.258
& 0.131 & 0.953 & 0.826
& 0.183 & 0.879
& \underline{0.108} & 0.970 & 0.981 \\
\hline

\multicolumn{14}{l}{\cellcolor{headerblue}\textit{Ours w/ Qwen3-VL-8B (Initial Head Anchor Only)}} \\
\textit{SocialDualis-B}
& 0.142 & 0.969
& 0.475 & 0.407 & 0.439
& 0.111 & 0.965 & 0.884
& \underline{0.132} & 0.955
& 0.121 & 0.965 & 0.987 \\
\textit{SocialDualis-L}
& \underline{0.126} & \underline{0.973}
& \underline{0.508} & \underline{0.442} & \underline{0.473}
& \textbf{0.095} & \underline{0.973} & 0.895
& \textbf{0.108} & \textbf{0.970}
& \textbf{0.107} & 0.969 & 0.986 \\
\textit{SocialDualis-G}
& \textbf{0.122} & \textbf{0.974}
& \textbf{0.517} & \textbf{0.463} & \textbf{0.489}
& 0.099 & 0.972 & 0.896
& \textbf{0.108} & \underline{0.969}
& 0.109 & 0.972 & 0.985 \\
\Xhline{2\arrayrulewidth}
\end{tabular}%
}
\end{table*}


\vspace{-2mm}
\paragraph{Automated Semantic Enrichment.}
As outlined in~\cref{fig:attention_tasks} (b), we first use a segmentation model~\cite{carion2026sam} to identify targets corresponding to human-annotated gaze points and track them across frames, distinguishing attention shifts between targets from movements within the same target. For gaze directed toward people, we leverage a human pose estimation model~\cite{khirodkar2026sapiens2} to identify finer-grained body regions, while a proprietary model~\cite{gemini3flash} assigns semantic labels to the attended entities. We also extract candidate social cues from human pose dynamics and tracked object movements to capture behavioral signals associated with attention changes. These outputs form temporally linked metadata associating each observer with attended target IDs, semantic labels, body regions, and candidate social cues. Together with human gaze annotations, this metadata supports subsequent social attention assessments. 

\vspace{-2mm}
\paragraph{Social Attention Assessment.}
As presented in~\cref{fig:attention_tasks} (c), we apply the evaluation protocols to \textit{DualisBench}. Human gaze annotations support localization, tracked target identities and region-level metadata support attention shifts, while candidate social cues and subsequent gaze annotations are used for future prediction. We evaluate three complementary aspects of social attention (see details in Supp.~\ref{supp:evaluation_protocols}):
\begin{itemize}
    \item \textbf{Gaze Localization.}
    Given an initial head anchor, models estimate person-specific gaze locations throughout a video. Predicted gaze points and heatmaps are compared with human annotations using normalized L2 distance and heatmap AUC, following established gaze estimation protocols~\cite{chong2020detecting,tafasca2023childplay}.

    \item \textbf{Attention Shifts.}
    Using human gaze annotations and temporally tracked target information, we identify attention shifts based on changes in attended targets or regions over time. We classify these events into \textit{inter-target} shifts between different entities and \textit{intra-target} shifts between distinct regions of the same person or object, using target IDs and region-level annotations. Estimated shifts are matched against annotated events based on both their onset timing and destination targets, with precision, recall, and F1 reported within temporal event windows.

    \item \textbf{Gaze Prediction.}
    We construct prediction cases around observed social cues, distinguishing \textit{Attention Capture} (AC), where attention shifts toward the acting participant, and \textit{Attention Following} (AF), where attention shifts toward the action or its target. As a counterpart to these attention predictions, \textit{Attention Maintenance} (AM) captures cases where attention remains on the current target over time. Given the observed video history ($V_{<t}$), models predict gaze at a fixed future horizon ($t+\Delta$), evaluated using L2 and heatmap AUC, with their last observed gaze estimates as baselines.
\end{itemize}


\section{Experiments}
\subsection{Experimental Setting}
\paragraph{Implementation \& Training Details.}
Our training data combine gaze supervision from \textit{DualisBench} and existing gaze datasets~\cite{recasens2015they,tomas2021goo,chong2020detecting,tafasca2023childplay}. For multimodal social reasoning, we curate approximately 145K QA pairs from the training splits of existing social video reasoning datasets~\cite{li2023intentqa,zhou2022audio,lee2024modeling,niu2026read,kim2026grasp}. These datasets provide complementary supervision for jointly learning dense gaze dynamics and multimodal social reasoning. We adopt a two-stage training strategy. In stage 1, we train the gaze modules to establish person-specific spatial grounding and temporal gaze modeling, keeping the MLLM and predictive video encoder frozen. In stage 2, we jointly optimize gaze and social QA objectives through shared social context, updating the gaze modules, predictive video encoder, and MLLM language component while freezing the MLLM visual encoder and multimodal projector. We evaluate three sizes of V-JEPA 2.1~\cite{mur2026v} and three MLLM backbones~\cite{wang2025internvl3,bai2025qwen3,team2026qwen3}. Training takes approximately two days on 8$\times$NVIDIA H200 GPUs with an effective batch size of 32. We include further details in Supp.~\ref{supp:implementation}.

\paragraph{Benchmarks \& Baselines.}
We evaluate gaze localization on \textit{DualisBench} and existing gaze benchmarks~\cite{chong2020detecting,tomas2021goo,tafasca2023childplay}, while assessing attention shifts and gaze prediction on video datasets following the protocols in \S\ref{sec:attention_benchmark}. We compare against existing gaze estimation methods~\cite{song2024vitgaze,tafasca2024sharingan,dai2026gazemoe,dai2025gazetarget360,ryan2025gaze,cao2026gaze}. For these baselines, we adopt an oracle-head setting that provides ground-truth head information at every frame. In contrast, \textit{SocialDualis} estimates person-specific gaze throughout the video using only an initial head anchor, without requiring subsequent head annotations.

For social video reasoning, we evaluate on diverse social QA benchmarks~\cite{fan2019understanding,lee2024modeling,mathur2025social,li2025towards,shi2025muma,niu2026read,kim2026grasp} covering human behavior, non-verbal communication, and multi-person interactions. We compare against general-purpose MLLMs~\cite{bai2025qwen2,yue2025mimo,wang2025internvl3,bai2025qwen3,yu2026minicpm,hong2025glm,team2026gemma,an2026llava,team2026qwen3} and specialized models~\cite{yang2025humanomniv2,qin2026humansense,ong2026omnisapiens,kim2026grasp} in human-centric and social video understanding. We additionally compare against a modular, agent-based gaze-informed reasoning approach~\cite{ye2026gazecot}, which integrates external gaze estimation with visual and textual prompting to support multimodal social reasoning. 

\subsection{Evaluation on Social Attention Dynamics}
\paragraph{Gaze Localization and Attention Shifts.}
As shown in~\cref{tab:gaze}, \textit{SocialDualis} demonstrates competitive gaze localization performance across diverse benchmarks, despite requiring only an initial head anchor while existing methods rely on per-frame oracle head annotations. Notably, our approach achieves strong localization performance on \textit{DualisBench}, which features challenging multi-person social interactions with frequent attention changes and multiple potential gaze targets. This is particularly encouraging given the difficulty of tracking person-specific attention amid ongoing interactions. Beyond localization, \textit{SocialDualis} outperforms frame-wise gaze estimation methods in attention shift detection, where predicted transitions are evaluated by matching their onset and their attended targets. The improvement in shift detection further suggests that \textit{SocialDualis} can model temporal changes in social attention, rather than simply estimating gaze at individual frames.

\begin{figure}[t]
\centering
\includegraphics[width=0.99\linewidth]{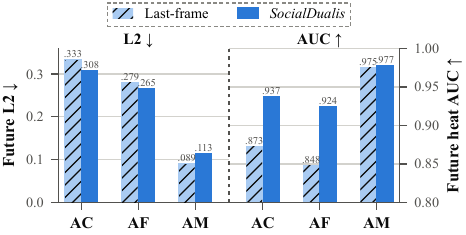}
\vspace{-5mm}
\caption{Future gaze prediction results. Last-frame uses the model's latest observed gaze estimate for prediction.}
\label{fig:future_gaze}
\end{figure}

\paragraph{Future Gaze Prediction.}
By integrating dense visual features with the shared social context from its language-based reasoning pathway, \textit{SocialDualis} goes beyond spatial gaze estimation to anticipate how attention may evolve during social interactions. As presented in~\cref{fig:future_gaze}, we evaluate three settings in \S\ref{sec:attention_benchmark} (AC, AF, and AM), comparing against a last-frame baseline that carries forward the model's latest observed gaze estimate. In both responsive settings (AC and AF), \textit{SocialDualis} more accurately anticipates gaze shifts associated with social cues, capturing changes in attention that cannot be predicted by simply maintaining the current gaze state. This improvement is particularly relevant to multi-person interactions, where the actions of one participant may redirect another person's attention toward the actor or the ongoing activity. In contrast, on AM, \textit{SocialDualis} achieves comparable heatmap AUC but higher L2 error than the last-frame baseline, which provides a strong reference as attention remains on the current target rather than shifting in response to social cues.

\begin{table}[t]
\centering
\small
\setlength{\tabcolsep}{3pt}
\caption{Comparison of multimodal social reasoning accuracy (\%). All models are evaluated under the same settings.}
\label{tab:socialqa}
\resizebox{0.99\linewidth}{!}{
\begin{tabular}{@{}l *{7}{c}@{}}
\Xhline{2\arrayrulewidth}
\multirow{2}{*}[-4pt]{Method}
& \makecell{\textbf{GRASP-}\\\textbf{Bench}}
& \makecell{\textbf{MMSI}}
& \makecell{\textbf{MuMA-}\\\textbf{ToM}}
& \makecell{\textbf{VACATION}}
& \makecell{\textbf{Online-}\\\textbf{MMSI}}
& \makecell{\textbf{R$^3$-}\\\textbf{Bench}} 
& \makecell{\textbf{Social}\\\textbf{Genome}} \\
\cmidrule(l{3pt}r{3pt}){2-2}
\cmidrule(l{3pt}r{3pt}){3-3}
\cmidrule(l{3pt}r{3pt}){4-4}
\cmidrule(l{3pt}r{3pt}){5-5}
\cmidrule(l{3pt}r{3pt}){6-6}
\cmidrule(l{3pt}r{3pt}){7-7}
\cmidrule(l{3pt}r{3pt}){8-8}
& test & test & test & test
& test & test & test \\
\hline

\multicolumn{8}{l}{\cellcolor{headergray}\textit{General-Purpose MLLMs}} \\
Qwen2.5-VL-7B~\cite{bai2025qwen2}
& 36.5 & 57.7 & 43.4 & 42.9
& 53.6 & 73.0 & 67.9 \\
MiMo-VL-7B-RL~\cite{yue2025mimo}
& 35.7 & 55.8 & 42.7 & 45.2
& 52.9 & 66.9 & 70.0 \\
MiniCPM-V-4.5~\cite{yu2026minicpm}
& 34.6 & 55.9 & 42.9 & 40.1
& 51.5 & 78.9 & 64.8 \\
GLM-4.6V-Flash~\cite{hong2025glm}
& 34.8 & 60.7 & 40.2 & 44.5
& 54.9 & 66.1 & 56.8 \\
LLaVA-OV-2-8B~\cite{an2026llava}
& 40.1 & 60.0 & 41.0 & 43.6
& 54.9 & 74.8 & 72.5 \\
Gemma-4-E4B~\cite{team2026gemma}
& 34.2 & 56.3 & 44.8 & 50.1
& 54.1 & 59.8 & 55.6 \\ \hline

\multicolumn{8}{l}{\cellcolor{headergray}\textit{Social Expert Models}} \\
HumanOmniV2~\cite{yang2025humanomniv2}
& 36.5 & 48.1 & 40.4 & 22.6
& 44.2 & 66.2 & 70.8 \\
HumanS-Omni-R~\cite{qin2026humansense}
& 34.4 & 52.5 & 43.4 & 25.5
& 48.4 & 68.6 & 64.8 \\
OmniSapiens 2.0~\cite{ong2026omnisapiens}
& 35.9 & 55.2 & 41.9 & 24.2
& 49.6 & 68.4 & 65.2 \\
Q3-VL-8B + \textit{SGR}~\cite{kim2026grasp}
& 50.4 & 60.1 & 43.2 & 27.5
& 56.0 & 61.1 & 60.5 \\
\hline

\multicolumn{8}{l}{\cellcolor{headerblue}\textit{Ours w/ MLLM Backbones}} \\
InternVL3.5-8B~\cite{wang2025internvl3}
& 36.6 & 53.0 & 41.4 & 41.9
& 49.9 & 76.4 & 62.9 \\
\quad + \textit{SocialDualis}
& 49.5 & 72.2 & 43.4 & \underline{51.3}
& 62.2 & 75.9 & 71.2 \\
Qwen3-VL-8B~\cite{bai2025qwen3}
& 38.3 & 59.7 & 44.2 & 35.4
& 55.9 & 74.4 & 70.8 \\
\quad + \textit{SocialDualis}
& 51.8 & \underline{73.3} & \underline{48.1} & 42.6
& \underline{65.3} & \underline{81.8} & 73.3 \\
Qwen3.5-9B~\cite{team2026qwen3}
& 43.0 & 61.6 & \textbf{48.3} & 51.2
& 55.2 & 80.6 & \underline{73.5} \\
\quad + \textit{SocialDualis}
& \textbf{54.5} & \textbf{75.0} & 47.1 & \textbf{53.6}
& \textbf{66.1} & \textbf{85.9} & \textbf{77.9} \\
\Xhline{2\arrayrulewidth}
\end{tabular}%
}
\vspace{-2mm}
\end{table}


\begin{table}[t]
\centering
\small
\setlength{\tabcolsep}{6.3pt}
\caption{Role of shared social context in gaze modeling on \textit{DualisBench} across different context settings.}
\label{tab:ablation_context}
\resizebox{0.95\linewidth}{!}{
\begin{tabular}{@{}l c cc c cc@{}}
\Xhline{2\arrayrulewidth}
\multirow{2}{*}[-4pt]{Method}
& \multirow{2}{*}[-4pt]{Condition}
& \multicolumn{2}{c}{\textbf{Localization}}
& \textbf{Shift}
& \multicolumn{2}{c}{\textbf{Prediction}} \\
\cmidrule(l{4pt}r{4pt}){3-4}
\cmidrule(l{4pt}r{4pt}){5-5}
\cmidrule(l{4pt}r{4pt}){6-7}
& & L2$\downarrow$ & AUC$\uparrow$
& F1$\uparrow$
& AC$\uparrow$ & AF$\uparrow$ \\
\hline

\multicolumn{7}{l}{\cellcolor{headerblue}\textit{Trained w/o Social Context $C$}} \\
Learnable $C$ & $F_v, C_\theta$
& 0.131 & 0.971
& 0.432
& 0.922 & 0.909 \\
\hline

\multicolumn{7}{l}{\cellcolor{headerblue}\textit{Test-time Intervention on $C$}} \\
Mismatched $C$ & $F_v, \tilde{C}$
& 0.137 & 0.969
& 0.414
& 0.920 & 0.904 \\
\cdashline{1-7}\noalign{\vskip 1.5pt}

\textit{SocialDualis} & $F_v, C$
& 0.122 & 0.974
& 0.489
& 0.937 & 0.924 \\
\Xhline{2\arrayrulewidth}
\end{tabular}%
}
\vspace{-2mm}
\end{table}


\subsection{Multimodal Social Reasoning}
Beyond tracking where individuals look, understanding social interactions requires higher-level reasoning about participants' behaviors, intentions, and relationships. Unlike gaze estimation methods that focus primarily on primitive predictions, \textit{SocialDualis} also supports multimodal social reasoning through its language pathway. As shown in~\cref{tab:socialqa}, our approach achieves competitive performance across diverse social QA benchmarks compared to general-purpose MLLMs and models specialized in human-centric video understanding. The results across three different backbones~\cite{wang2025internvl3,bai2025qwen3,team2026qwen3} further demonstrate that \textit{SocialDualis} can jointly support dense gaze modeling and higher-level social reasoning within a unified framework, without compromising the distinct roles of its two representations.

\begin{figure}[t]
\centering
\includegraphics[width=0.95\linewidth]{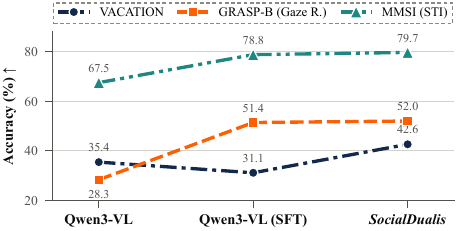}
\vspace{-4mm}
\caption{Shared-context conditioning and joint supervision for gaze-related social reasoning across 3 benchmarks.}
\vspace{-2mm}
\label{fig:ablation_joint}
\end{figure}

\subsection{Ablation and Diagnostic Analysis}
\paragraph{Role of Shared Social Context.}
The shared social context $C$ provides interaction-level information from the MLLM's reasoning pathway to dense gaze modeling. To examine its role, we compare \textit{SocialDualis} against a variant trained with learnable context embeddings $C_{\theta}$ (\textit{i.e.,} w/o MLLM-derived social context) and a test-time intervention that replaces $C$ with mismatched contextual representations. As shown in~\cref{tab:ablation_context}, \textit{SocialDualis} achieves stronger gaze localization and attention shift detection, along with improved prediction for attention capture. The performance degradation under mismatched context further indicates the importance of contextual information aligned with the ongoing social interaction for modeling gaze dynamics.

\vspace{-2mm}
\paragraph{Joint Training for Social Reasoning.}
While the previous analysis examines how shared social context $C$ supports gaze modeling, we further investigate how joint training through $C$ affects multimodal social reasoning. We compare \textit{SocialDualis} against the pretrained Qwen3-VL backbone and its instruction-tuned counterpart (SFT) on three gaze-related reasoning benchmarks~\cite{fan2019understanding,lee2024modeling,kim2026grasp}. The SFT baseline is trained with the same social QA data and training settings, but without joint gaze supervision. As illustrated in~\cref{fig:ablation_joint}, instruction tuning improves performance on some benchmarks but shows inconsistent gains across tasks. In contrast, \textit{SocialDualis} outperforms the SFT baseline across all three benchmarks, with the largest improvement on VACATION, highlighting the additional benefit of joint gaze supervision through shared contextual representations.

\vspace{-2mm}
\paragraph{Dissecting Gaze Modeling.}
Beyond frame-level gaze localization, modeling social attention across video requires capturing how gaze changes over time and anticipating future responses to social cues. We therefore introduce two complementary objectives: trajectory-level supervision through flow matching to capture temporal gaze dynamics, and context-conditioned future gaze supervision to predict subsequent attention states. As shown in~\cref{tab:ablation_dynamics}, incorporating flow matching ($\mathcal{L}_{\mathrm{flow}}$) improves both gaze localization and attention shift detection, demonstrating the benefit of learning gaze trajectories beyond individual frames. This improvement is particularly relevant to attention shifts, where evaluation requires identifying both the timing and destination of gaze transitions. Future gaze supervision ($\mathcal{L}_{\mathrm{future}}$) is critical for prediction, as removing it leaves the future pathway without direct supervision and substantially degrades heatmap AUC across all three categories.

\begin{table}[t]
\centering
\small
\caption{Ablation of the flow matching and future gaze losses for gaze dynamics on \textit{DualisBench}.}
\label{tab:ablation_dynamics}
\vspace{2mm}
\begin{minipage}{\linewidth}
\centering
(a) Effect of flow matching on localization and shifts.
\setlength{\tabcolsep}{4.4pt}
\resizebox{0.95\linewidth}{!}{%
\begin{tabular}{@{}l c cc ccc@{}}
\Xhline{2\arrayrulewidth}
\multirow{2}{*}[-4pt]{Method}
& \multirow{2}{*}[-4pt]{$\mathcal{L}_{\mathrm{flow}}$}
& \multicolumn{2}{c}{\textbf{Gaze Localization}}
& \multicolumn{3}{c}{\textbf{Attention Shifts}} \\
\cmidrule(l{4pt}r{4pt}){3-4}
\cmidrule(l{4pt}r{4pt}){5-7}
& & L2$\downarrow$ & AUC$\uparrow$
& P$\uparrow$ & R$\uparrow$ & F1$\uparrow$ \\
\hline
\multirow{2}{*}{\textit{SocialDualis}}
& \xmark & 0.145 & 0.965
& 0.386 & 0.370 & 0.378 \\
& \cmark & 0.122 & 0.974
& 0.517 & 0.463 & 0.489 \\
\Xhline{2\arrayrulewidth}
\end{tabular}%
}
\end{minipage}

\vspace{1mm}
\begin{minipage}{\linewidth}
\centering
(b) Effect of the future gaze loss on gaze prediction.
\setlength{\tabcolsep}{4.4pt}
\resizebox{0.95\linewidth}{!}{%
\begin{tabular}{@{}l c cccccc@{}}
\Xhline{2\arrayrulewidth}
\multirow{2}{*}[-4pt]{Method}
& \multirow{2}{*}[-4pt]{$\mathcal{L}_{\mathrm{future}}$}
& \multicolumn{2}{c}{\textbf{AC}}
& \multicolumn{2}{c}{\textbf{AF}}
& \multicolumn{2}{c}{\textbf{AM}} \\
\cmidrule(l{4pt}r{4pt}){3-4}
\cmidrule(l{4pt}r{4pt}){5-6}
\cmidrule(l{4pt}r{4pt}){7-8}
& & L2$\downarrow$ & AUC$\uparrow$
& L2$\downarrow$ & AUC$\uparrow$
& L2$\downarrow$ & AUC$\uparrow$ \\
\hline
\multirow{2}{*}{\textit{SocialDualis}}
& \xmark & 0.409 & 0.539
& 0.432 & 0.391
& 0.452 & 0.396 \\
& \cmark & 0.308 & 0.937
& 0.265 & 0.924
& 0.113 & 0.977 \\
\Xhline{2\arrayrulewidth}
\end{tabular}%
}
\end{minipage}
\vspace{-1mm}
\end{table}

\begin{table}[t]
\centering
\small
\setlength{\tabcolsep}{4.4pt}
\caption{Comparison of joint learning with modular and agentic gaze reasoning. Baselines obtain head boxes with a pretrained face detector~\cite{deng2020retinaface}, and latency excludes head detection, which \textit{SocialDualis} does not require.}
\label{tab:modular_agentic}
\resizebox{0.95\linewidth}{!}{
\begin{tabular}{@{}l c ccc cc@{}}
\Xhline{2\arrayrulewidth}
\multirow{2}{*}[-4pt]{Method}
& \multirow{2}{*}[-4pt]{Gaze Cue}
& {\footnotesize\textbf{VACATION}}
& {\footnotesize\textbf{GRASP-B}}
& {\footnotesize\textbf{MMSI}}
& \multicolumn{2}{c}{\footnotesize\textbf{Latency (ms)$\downarrow$}} \\
\cmidrule(l{3pt}r{3pt}){3-3}
\cmidrule(l{3pt}r{3pt}){4-4}
\cmidrule(l{3pt}r{3pt}){5-5}
\cmidrule(l{3pt}r{3pt}){6-7}
& & Acc. & Gaze R. & STI & TTFT & TTLT \\
\hline
\multicolumn{7}{l}{\cellcolor{headergray}\textit{Modular: Gaze Estimator + Qwen3-VL-8B}} \\
\multirow{2}{*}{Gaze-LLE~\cite{ryan2025gaze}}
& VO
& 29.7 & 30.6 & 62.0 & \underline{1807} & \underline{1839} \\
& TP
& 35.9 & 32.8 & 65.7 & 1866 & 1899 \\
\cdashline{1-7}\noalign{\vskip 1.5pt}
\multirow{2}{*}{GazeAnywhere~\cite{cao2026gaze}}
& VO
& 30.4 & \underline{33.6} & 62.0 & 3709 & 3743 \\
& TP
& 35.0 & 33.0 & \underline{65.8} & 3771 & 3804 \\
\hline

\multicolumn{7}{l}{\cellcolor{headergray}\textit{Agentic: w/ Qwen3-VL-8B}} \\
GazeCoT~\cite{ye2026gazecot} & ROI
& \underline{40.9} & 32.3 & \underline{65.8} & 5994 & 6014 \\
\hline

\multicolumn{7}{l}{\cellcolor{headerblue}\textit{Ours: w/ Qwen3-VL-8B}} \\
\textit{SocialDualis} & Latent $C$
& \textbf{42.6} & \textbf{52.0} & \textbf{79.7} & \textbf{265} & \textbf{309} \\
\Xhline{2\arrayrulewidth}
\end{tabular}
}
\vspace{-2mm}
\end{table}


\vspace{-3mm}
\paragraph{Comparison with Modular \& Agentic Baselines.}
We further examine approaches to integrating gaze information into multimodal social reasoning, comparing our joint learning framework with modular and agentic alternatives. For modular baselines, we combine pretrained gaze estimators~\cite{ryan2025gaze,cao2026gaze} with off-the-shelf Qwen3-VL-8B, providing predicted gaze locations through visual overlays (VO) or textual coordinates (TP). We also consider GazeCoT~\cite{ye2026gazecot}, an agentic approach incorporating gaze-guided regions of interest (ROI) into reasoning. As summarized in~\cref{tab:modular_agentic}, modular gaze cues show inconsistent gains, while agentic reasoning improves certain tasks but remains limited in gaze-related social reasoning. In contrast, \textit{SocialDualis} consistently outperforms these baselines across all three benchmarks with substantially lower average inference latency (measured on a single H100 GPU), without requiring external gaze cues or additional inference stages. We include additional analyses and qualitative results in Supp.~\ref{supp:additional_results}.

\section{Conclusion}
We introduce \textit{SocialDualis}, a dual-representation framework connecting person-specific gaze dynamics with multimodal social reasoning through shared context. Joint gaze and QA supervision connects fine-grained spatial perception with broader social context while updating the MLLM backbone. We also present \textit{DualisBench}, combining dense gaze annotations across 217K video frames with semantic enrichment to evaluate gaze localization, attention shifts, and future prediction. Across multiple MLLM backbones, our approach demonstrates strong performance in dense gaze dynamics and multimodal social reasoning.

\clearpage
\newpage

{
    \small
    \bibliographystyle{ieeenat_fullname}
    \bibliography{main}
}

\clearpage
\appendix

\setcounter{page}{1}
\maketitlesupplementary

\section*{Appendix Contents}

\startcontents[appendices]
\printcontents[appendices]{}{1}{}

\newpage

\section{Additional \textit{SocialDualis} Details}
\label{supp:method_details}
\subsection{Gaze Pathway}
\label{supp:gaze_pathway}
As described in \S\ref{sec:gaze_dynamics}, the gaze pathway models the gaze of each person from $F_v$ and $C$. The video encoder $E_{\phi}$ encodes 64 frames sampled at 5\,fps into $F_v$. Each person has 64 gaze queries $Q_g$, one per input frame. Each block of $\mathcal{T}_{\varphi}$ applies self-attention, cross-attention to $F_v$ and to $C$, and an MLP.

For spatial localization, a spatial decoder processes, at each frame, the $24{\times}24$ scene tokens of $F_v$ together with the $24{\times}24$ tokens of a local crop encoded by $E_{\phi}$. The crop is a square region centered at the initial head anchor with a side length of 35\% of the shorter image side. Each scene token is first summed with $F_g[p,t]$ and a Gaussian map centered at the initial head anchor. Each decoder block applies self-attention over the scene and crop tokens and cross-attention to $C$. The scene tokens are then upsampled to $H_g$ by convolutional layers, and the gaze point is obtained from the heatmap peak. A linear head on $F_g$ predicts whether the gaze target lies inside the frame.

\subsection{Flow and Future Heads}
\label{supp:flow_future}
\paragraph{Gaze Flow.}
Following conditional flow matching~\cite{lipman2022flow}, for each person, let $x_1$ be the annotated gaze trajectory and $x_0\sim\mathcal{N}(0,I)$ Gaussian noise of the same shape. With flow time $\tau\sim\mathcal{U}(0,1)$ sampled per person, the intermediate trajectory and the flow loss are
\begin{equation}
x_{\tau}=(1-\tau)\,x_0+\tau\,x_1, \quad
\mathcal{L}_{\mathrm{flow}}=\big\|\hat{u}_{\tau}-(x_1-x_0)\big\|_2^2,
\label{eq:supp_flow}
\end{equation}
where $\hat{u}_{\tau}$ is the velocity predicted by the flow head. The flow head adds linear embeddings of $x_{\tau}[p,t]$ and $\tau$ to $F_g[p,t]$, processes them with four self-attention blocks over time, and outputs a 2D velocity for each frame.

\paragraph{Future Gaze.}
$F_{v,<t}$ is obtained by a separate forward pass of $E_{\phi}$ on the prefix $V_{<t}$ rather than by truncating $F_v$, since $E_{\phi}$ attends bidirectionally over time. In~\cref{eq_qf}, $F_{v,<t}$ is the last temporal slice of the prefix features. Within $\mathcal{T}_{\varphi}$, an attention mask implements the asymmetric self-attention: $Q_g$ attends to both $Q_g$ and $Q_f$, whereas $Q_f$ attends only to $Q_f$. In cross-attention, $Q_g$ reads the full-video features $F_v$, whereas each spatial query of $Q_f$ reads the prefix features of its own cell across time. The prediction target is the gaze two frames after the end of the observed prefix. At evaluation, both $F_{v,<t}$ and $C_{<t}$ are computed from the observed prefix $V_{<t}$ alone; the MLLM and the video encoder are run again on the prefix for each prediction case, so no frame after $t$ is accessible.

\subsection{Language Pathway}
\label{supp:language_pathway}
\textit{SocialDualis} assigns dense visual processing and social reasoning to separate pathways. Attention can shift within a few frames, so gaze modeling requires dense temporal sampling, whereas social reasoning relies on context spread over the whole video. Feeding $F_v$ directly into $\mathcal{M}_{\theta}$ would add $32{\times}24{\times}24{=}18{,}432$ tokens per video to its input sequence. Instead, the MLLM processes the video at 2\,fps with its own vision encoder and projector, separately from $E_{\phi}$, and $F_v$ is processed only by the gaze pathway. The two pathways are connected through the context tokens, which add only $M{=}32$ tokens to the input of $\mathcal{M}_{\theta}$.

Analogous to latent-token reasoning~\cite{li2026latent}, in which learnable tokens appended to the input of an MLLM capture visual information useful for reasoning in their hidden states, the context tokens are special tokens of the MLLM vocabulary placed after the visual tokens and before the question, and $C$ is taken from their final-layer hidden states. The context tokens are trained through $\mathcal{L}_{\mathrm{gaze}}$, since the gaze pathway reads $C$, and through $\mathcal{L}_{\mathrm{QA}}$, since the answer tokens attend to them. Since the context tokens precede the question, $C$ does not depend on the question. The language head generates the answer in the same forward pass, and $\mathcal{L}_{\mathrm{QA}}$ is the cross-entropy over the answer tokens. Samples without QA annotations are trained only with $\mathcal{L}_{\mathrm{gaze}}$, and samples without gaze annotations only with $\mathcal{L}_{\mathrm{QA}}$.

\begin{table}[h]
\centering
\caption{Architecture details of \textit{SocialDualis} in its default configuration with Qwen3-VL-8B~\cite{bai2025qwen3} and V-JEPA 2.1 ViT-g~\cite{mur2026v}.}
\label{tab:supp_arch}
\small
\resizebox{\linewidth}{!}{
\begin{tabular}{@{}ll@{}}
\toprule
Component & Setting \\
\midrule
MLLM $\mathcal{M}_{\theta}$ & Qwen3-VL-8B, 2 FPS, $\le$128 frames \\
Context tokens $C$ & $M{=}32$, $d_{\mathrm{L}}{=}4096$ \\
Video encoder $E_{\phi}$ & V-JEPA 2.1 ViT-g, 64 frames at 5 FPS, $384^2$ \\
Video features $F_v$ & $32{\times}24{\times}24$ tokens, 1408-d \\
Local crop & $384^2$, $24{\times}24$ tokens \\
Gaze Transformer $\mathcal{T}_{\varphi}$ & 6 blocks, 512-d \\
Gaze queries $Q_g$ & 64 per person (one per frame) \\
Future queries $Q_f$ & $24{\times}24$ per person \\
Spatial decoder & 3 blocks, 256-d, 4$\times$ upsampling \\
Heatmaps $H_g$, $H_f$ & $96{\times}96$ \\
Flow head & 4 blocks, 512-d \\
Prediction horizon & 2 frames \\
\bottomrule
\end{tabular}
}
\end{table}

\subsection{Training Objectives}
\label{supp:objectives}
For gaze modeling, the gaze head is supervised by $\mathcal{L}_{\mathrm{heat}}$ with Gaussian targets centered at the annotated gaze points, together with a BCE loss $\mathcal{L}_{\mathrm{io}}$ on the in/out prediction. The flow head is trained with $\mathcal{L}_{\mathrm{flow}}$ in~\cref{eq:supp_flow}, and the future heatmaps $H_f$ are supervised by $\mathcal{L}_{\mathrm{future}}$ in the same way as $\mathcal{L}_{\mathrm{heat}}$. The final gaze objective in~\cref{eq:joint_objective} is then
\begin{equation}
\begin{aligned}
\mathcal{L}_{\mathrm{gaze}} ={}& \lambda_{\mathrm{heat}}\mathcal{L}_{\mathrm{heat}} + \mathcal{L}_{\mathrm{io}} \\
&+ \lambda_{\mathrm{flow}}\mathcal{L}_{\mathrm{flow}} + \lambda_{\mathrm{future}}\mathcal{L}_{\mathrm{future}}.
\end{aligned}
\label{eq:supp_gaze_loss}
\end{equation}
We set $\lambda_{\mathrm{heat}}{=}2$ and $\lambda_{\mathrm{flow}}{=}\lambda_{\mathrm{future}}{=}1$, and use $\lambda_g{=}2$ in Stage~2. In Stage~2, $\mathcal{L}_{\mathrm{future}}$ is applied to a designated person whose consensus gaze is available both at the end of the prefix and two frames later. The consensus point is the mean of the annotated points from the agreeing majority of annotators. Shift and hold cases are balanced to equal total weight.

\section{Detailed \textit{DualisBench} Construction}
\label{supp:dualisbench_construction}

\subsection{Source Videos}
\label{supp:source_videos}
We collect dense, person-specific gaze annotations on 133 multi-person interaction video clips~\cite{kim2026grasp} (216,904 frames in total at 5\,fps, 1,631 frames per clip on average) that exhibit a high prevalence of deictic gestures and a diverse range of social settings, such as people playing board games at a table or conversing on the street.

\subsection{Human Gaze Annotation}
\label{supp:human_annotation}
The annotations were produced by a professional annotation service, which we supplied with the videos along with explicit annotation instructions. First, ID-consistent face bounding boxes are added for every person in a clip. Then, three independent annotators review every frame and mark the location of the most likely target of each person's gaze. We retain the three sets of gaze points separately rather than merging them into a single consensus point, so that frames in which annotators disagree about the target are preserved. The number of annotators per gaze target therefore serves as a measure of the uncertainty inherent in identifying the target of gaze in visually complex social scenes.

To ensure consistency, annotators followed a fixed set of guidelines, summarized as follows:
\begin{enumerate}[label=(\arabic*),leftmargin=*,itemsep=1pt,topsep=2pt]
  \item Place the point on the person or object nearest to the location that you believe the subject is looking at.
  \item If the target is occluded, do not annotate a point on the occluding object to denote a point the camera cannot see; if the target is only partially occluded, place the point on its nearest visible part.
  \item If the eyes are not visible, annotate a gaze point only when the frame provides sufficient context to infer the target (\eg, a person looking down at their phone).
  \item Mark points clearly inside the boundary of a single object rather than on its edge, so that nearby objects are not annotated by mistake.
  \item If the target is ambiguous, \eg, the person and the target are far apart, or several objects are clustered together, annotate what you believe is the most likely target.
  \item If a frame does not contain enough information to annotate a gaze point for a given person, label the cause as target-side (target occluded or out of frame) or person-side (\eg, face covered, eyes blinking).
\end{enumerate}

\subsection{Quality Control}
\label{supp:quality_control}
The annotation service's quality assurance team and our research team reviewed the resulting annotations for adherence to these guidelines. Only 1.3\% of the face bounding boxes received responses from fewer than three annotators.

\subsection{Annotation Statistics}
\label{supp:annotation_statistics}
The annotation process produced 384,568 face bounding boxes with annotated gaze targets, containing 883,880 gaze points in total. Of these boxes, 194,447 (50.6\%) carry gaze points from all three annotators, 110,418 from two, and 79,703 from one. \cref{tab:supp_annotation_stats} summarizes the annotation statistics.

\begin{table}[h]
\centering
\small
\caption{\textit{DualisBench} human gaze annotation statistics.}
\label{tab:supp_annotation_stats}
\begin{tabular}{@{}lr@{}}
\toprule
Statistic & Value \\
\midrule
Clips & 133 \\
Frames (5\,fps) & 216,904 \\
Total duration & 12.1\,h \\
Face bounding boxes & 698,422 \\
Face bounding boxes per frame & 3.22 \\
\midrule
Face bounding boxes with $\geq$1 gaze point & 384,568 (55.1\%) \\
\quad annotated by 3 annotators & 194,447 (50.6\%) \\
\quad annotated by 2 annotators & 110,418 (28.7\%) \\
\quad annotated by 1 annotator & 79,703 (20.7\%) \\
Gaze points & 883,880 \\
Gaze points per annotated face bounding box & 2.30 \\
\midrule
Uncertain responses, person-side & 533,694 \\
Uncertain responses, target-side & 662,906 \\
\bottomrule
\end{tabular}
\end{table}


\subsection{Automated Semantic Enrichment}
\label{supp:semantic_enrichment}
We enrich the test splits of \textit{DualisBench}, VAT, and ChildPlay with target-level metadata, summarized in~\cref{tab:supp_enrichment}. The automatic labels serve as candidate metadata for constructing and categorizing evaluation items; they do not modify the human gaze annotations and are never given to the models.

\paragraph{Target Segmentation and Tracking.}
For each annotated gaze point, SAM~3~\cite{carion2026sam} segments the entity under the point, and the masks are linked across frames within each shot to assign target IDs.

\paragraph{Body Regions and Semantic Labels.}
For person targets, the Sapiens2 pose and segmentation models~\cite{khirodkar2026sapiens2} assign the body region under the gaze point. Gemini~3 Flash~\cite{gemini3flash} independently assigns a short semantic label to each target and verifies its entity type and body region. Points with conflicting evidence across models are dropped.

\paragraph{Social Cues.}
For \textit{DualisBench}, we use the human gesture annotations of SocialGesture~\cite{cao2025socialgesture}, including pointing, showing, giving, and reaching, and link the acting person to the tracked identities. For VAT and ChildPlay, which lack gesture annotations, we extract candidate cues from the Sapiens2 keypoints and the tracked object masks, including visible hand activity, index-finger pointing, and hand--object co-motion.

\begin{table}[h]
\centering
\small
\caption{Statistics of the automated semantic enrichment on the test splits of \textit{DualisBench}, VAT, and ChildPlay.}
\label{tab:supp_enrichment}
\begin{tabular}{@{}lr@{}}
\toprule
Statistic & Value \\
\midrule
Test videos & 49 \\
Gaze points & 195,480 \\
\quad with target mask & 173,755 (88.9\%) \\
\quad with target ID & 165,703 (84.8\%) \\
\midrule
Person targets & 107,184 (64.7\%) \\
Object targets & 58,519 (35.3\%) \\
Distinct object labels & 691 \\
\bottomrule
\end{tabular}
\end{table}


\section{Detailed Evaluation Protocols}
\label{supp:evaluation_protocols}
We evaluate gaze localization on the test splits of \textit{DualisBench}, VAT~\cite{chong2020detecting}, GOO-Real~\cite{tomas2021goo}, and ChildPlay~\cite{tafasca2023childplay}, and attention shifts and gaze prediction on the three video datasets, \textit{DualisBench}, VAT, and ChildPlay. Videos are sampled at 5\,fps, and gaze coordinates are normalized by the image width and height. The \textit{DualisBench} test split contains 18 clips with 83 annotated people and 58,863 annotated person-frames.

\subsection{Gaze Localization}
\label{supp:eval_localization}
Models predict a gaze point and a heatmap for each person at every frame, given the initial head anchor for \textit{SocialDualis} and the ground-truth head box at every frame for gaze baselines. L2 is the distance between the predicted point and the mean of the annotated gaze points, and AUC is computed on the predicted heatmap with the cells containing annotated points as positives. Both metrics are averaged over all person-frames with in-frame gaze annotations. For VAT and ChildPlay, we additionally report AP for in/out prediction~\cite{chong2020detecting}, pooled over all person-frames. AP is not defined on \textit{DualisBench}, where all annotated gaze targets lie inside the frame.

\subsection{Attention Shifts}
\label{supp:eval_shift}
\paragraph{Shift Detection.}
We apply the same shift detector to ground-truth and predicted gaze trajectories. At each boundary between consecutive frames, let $A$ and $B$ be the mean gaze points of the two frames before and after the boundary, and let $D=\|B-A\|_2$. A shift is detected when $D$ exceeds a dataset-specific threshold and the two points on each side lie within $\min(0.04, D/2)$ of each other. The threshold is the 99th percentile of $D$ within ground-truth segments in which the same target and body region are labeled for at least six consecutive frames.

\paragraph{Ground-Truth Events.}
Ground-truth shifts additionally require the three frames on each side of the boundary to stay within $\min(0.1, D/2)$ of $A$ and $B$, respectively, within the same shot. Using the tracked target IDs, a shift is labeled \textit{inter-target} when the most frequent target IDs before and after the boundary differ, and \textit{intra-target} when the target is the same person or object but the most frequent region changes. Shifts with unresolved targets or regions and movements within the same region are excluded from scoring. In total, 2,227 ground-truth events from 41 test videos are scored.

\paragraph{Matching and Metrics.}
A predicted shift is matched to a ground-truth event based on its onset timing and destination: its boundary must lie within 3 frames of the event and its end point within $D/2$ of $B$, with its start point also within $D/2$ of $A$, where $D$ is the ground-truth shift distance. We perform one-to-one maximum matching, so each ground-truth event is matched at most once. Predicted shifts that cross a shot boundary, fall in gaps of the ground-truth annotations, or coincide with excluded movements are treated as neutral rather than false positives. Precision, recall, and F1 are computed from the total numbers of true positives, false positives, and false negatives over all events.

\subsection{Gaze Prediction}
\label{supp:eval_prediction}
\paragraph{Cues and Cutoffs.}
We use the social cues described in Supp.~\ref{supp:semantic_enrichment}. For each cue, we place cutoffs at zero to four frames after the cue, independently of the subsequent gaze, and construct a query for each cutoff and observer.

\paragraph{Categories.}
Each query requires the observer to attend to the same target $A$ at the last two observed frames. A query is a response when the observer attends to a new target $B$ associated with the cue at both two and three frames after the cutoff. Responses are labeled \textit{Attention Capture} (AC) when $B$ is the acting person, and \textit{Attention Following} (AF) when $B$ is the actor's hand or the referent of the pointing or co-motion. \textit{Attention Maintenance} (AM) queries are matched non-response queries from the same cues, in which the observer keeps attending to $A$ at both future frames. Queries with other outcomes are excluded. The final set contains 105 AC, 71 AF, and 171 AM queries from 25 source videos.

\paragraph{Inputs and Metrics.}
Models receive the video prefix ending at the cutoff and the initial head anchor, and predict the gaze two frames after the cutoff. We report the L2 distance to the annotated gaze point and heatmap AUC on a $64{\times}64$ grid. The last observed gaze estimate of the same model serves as the baseline. Scores are averaged over queries within each cue--observer episode, then over episodes within each source video, and finally over source videos with equal weight.

\subsection{Social QA}
\label{supp:eval_socialqa}
We evaluate social video reasoning on the test splits of GRASP-Bench~\cite{kim2026grasp}, MMSI~\cite{lee2024modeling}, MuMA-ToM~\cite{shi2025muma}, VACATION~\cite{fan2019understanding}, Online-MMSI~\cite{li2025towards}, R$^3$-Bench~\cite{niu2026read}, and Social Genome~\cite{mathur2025social}. These benchmarks test key aspects of social understanding, including reasoning about gaze, gestures, body language, conversational participants, and individuals' beliefs, intents, and emotions. All benchmarks are evaluated as multiple-choice QA, and we report accuracy. For VACATION, we convert its atomic and event-level gaze communication labels into multiple-choice questions. Answers are generated with greedy decoding, and the selected option is extracted with a rule-based answer parser.

\section{Implementation Details}
\label{supp:implementation}

\subsection{Training Details}
\label{supp:training_details}
\paragraph{Training Data.}
Stage~1 uses only gaze supervision from static images and videos. Stage~2 combines approximately 145K QA pairs with gaze supervision from videos. Each QA pair is used once, and gaze annotations on the same video segment are attached to it when available. Video segments with gaze annotations but no QA pair are included as gaze-only samples. No test videos from \textit{DualisBench}, the existing gaze benchmarks, or the evaluated QA benchmarks are used for training.

\paragraph{Hyperparameters.}
\cref{tab:train_hparams} summarizes the optimization settings of both stages, which use AdamW~\cite{loshchilov2017decoupled} and DeepSpeed ZeRO-2~\cite{rajbhandari2020zero}, including the learning rate of each module group.

\begin{table}[h!]
\centering
\caption{Detailed training hyperparameters.}
\label{tab:train_hparams}
\small
\resizebox{\linewidth}{!}{
\begin{tabular}{@{}lll@{}}
\toprule
Config                          & Stage 1                   & Stage 2 \\
\midrule
Input frames (MLLM)             & 2 FPS                     & 2 FPS \\
Input frames (video encoder)    & 5 FPS                     & 5 FPS \\
LR scheduler                    & Cosine with warm-up       & Cosine with warm-up \\
Warm-up ratio                   & 0.03                      & 0.03 \\
Optimizer                       & AdamW ($\beta_1{=}0.9$, $\beta_2{=}0.999$) & AdamW \\
Global batch size               & 32                        & 32 \\
Learning rate (LLM)             & --                        & $2 \times 10^{-6}$ \\
Learning rate (video encoder)   & --                        & $1 \times 10^{-5}$ \\
Learning rate (gaze modules)    & $1 \times 10^{-4}$        & $1 \times 10^{-4}$ \\
Learning rate (spatial decoder) & $1 \times 10^{-3}$        & $1 \times 10^{-4}$ \\
Weight decay                    & $1 \times 10^{-3}$        & $1 \times 10^{-3}$ \\
Gradient clipping               & 1.0                       & 1.0 \\
Training precision              & \textit{bfloat16}         & \textit{bfloat16} \\
DeepSpeed                       & ZeRO-2                    & ZeRO-2 \\
Epochs                          & 5                         & 1 \\
\bottomrule
\end{tabular}
}
\end{table}


\subsection{Inference Details}
\label{supp:inference}
For gaze estimation, videos longer than 64 frames are divided into consecutive 64-frame windows, each using the same initial head anchor, and the predictions of all windows are concatenated.

\section{Additional Results and Analysis}
\label{supp:additional_results}

\subsection{Video Encoder Comparison}
\label{supp:encoder_comparison}
\begin{figure}[h]
\centering
\begin{minipage}{\linewidth}
\centering
(a) Gaze Localization\par\vspace{1mm}
\includegraphics[width=0.95\linewidth]{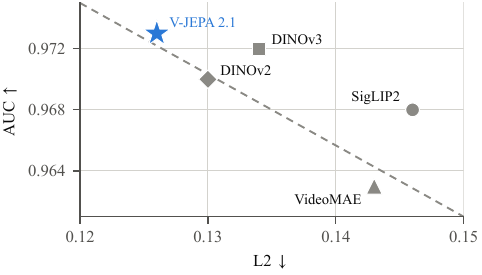}
\end{minipage}
\par\vspace{2mm}
\begin{minipage}{\linewidth}
\centering
(b) Attention Shift\par\vspace{1mm}
\includegraphics[width=0.95\linewidth]{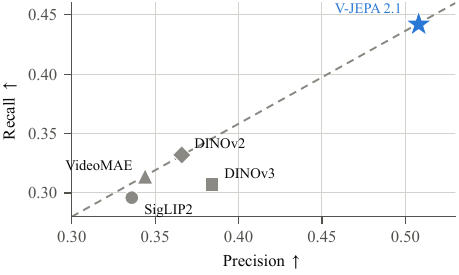}
\end{minipage}
\vspace{-3.5mm}
\caption{Comparison of video encoders on gaze localization and attention shift. All encoders, including V-JEPA 2.1, use the ViT-L size for a fair comparison.}
\label{fig:supp_encoder}
\end{figure}

\textit{SocialDualis} builds the gaze pathway on a predictive video encoder, V-JEPA 2.1~\cite{mur2026v}, which learns representations by predicting masked spatiotemporal regions in a latent space, to capture the temporal dynamics underlying attention state transitions. To examine this choice, we replace V-JEPA 2.1 with image and video encoders of the same ViT-L size, DINOv2~\cite{oquab2023dinov2}, DINOv3~\cite{simeoni2025dinov3}, SigLIP2~\cite{tschannen2025siglip}, and VideoMAE~\cite{tong2022videomae}, keeping the rest of the framework and the training data unchanged. Since these encoders are not designed to predict future states, we mainly compare them on gaze localization and attention shift. As shown in~\cref{fig:supp_encoder}, V-JEPA 2.1 performs best on both tasks among the compared encoders, suggesting that predictive video representations are beneficial for modeling attention dynamics.

\subsection{Temporal Tolerance of Attention Shifts}
\label{supp:shift_tolerance}
\begin{figure}[h]
\centering
\includegraphics[width=\linewidth]{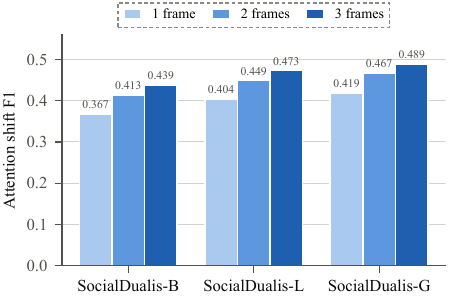}
\vspace{-7.5mm}
\caption{Attention shift F1 under different temporal tolerances.}
\label{fig:supp_shift_tolerance}
\end{figure}

We further evaluate attention shift detection under stricter temporal tolerances. \cref{fig:supp_shift_tolerance} reports the F1 of \textit{SocialDualis}-B, -L, and -G when a predicted shift must lie within 1, 2, or 3 frames of the ground-truth event, where 3 frames corresponds to \cref{tab:gaze} and all other matching criteria are unchanged. F1 decreases by about 0.07 from 3 frames to 1 frame while the ordering across encoder sizes is preserved, and all variants remain above the best gaze baseline in \cref{tab:gaze} even with 1 frame.

\subsection{Qualitative Results}
\label{supp:qualitative}
\begin{figure*}[t]
\centering
\includegraphics[width=\textwidth]{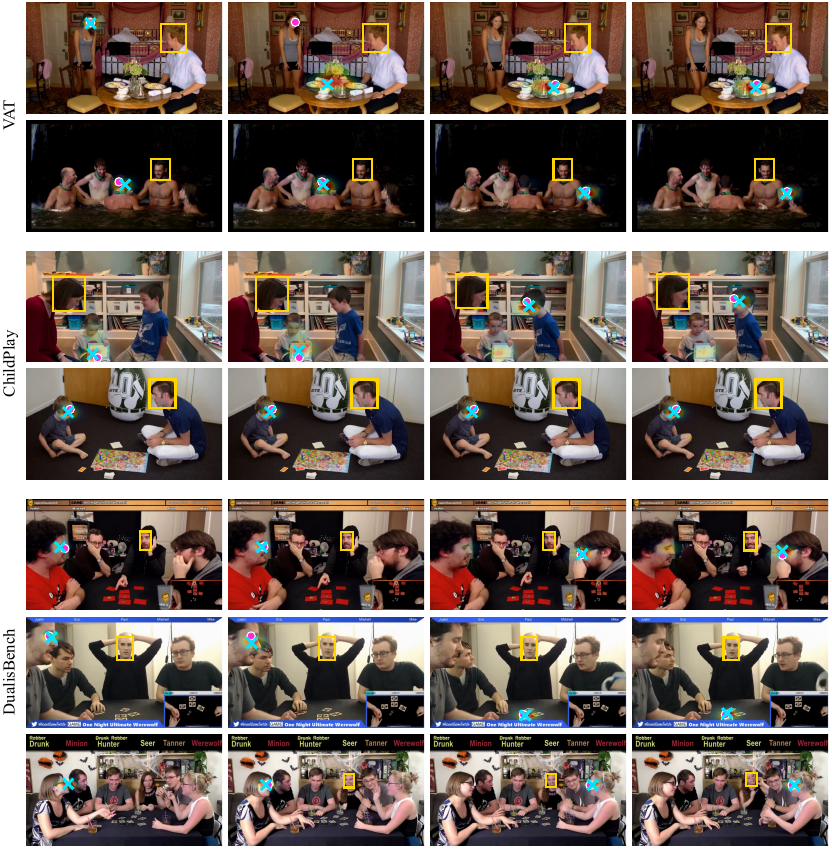}
\vspace{-7.5mm}
\caption{Qualitative results of gaze localization on VAT, ChildPlay, and \textit{DualisBench}. Heatmaps and cyan crosses show the predicted gaze, magenta circles the ground-truth gaze, and yellow boxes the person whose gaze is estimated.}
\label{fig:supp_qual_gaze}
\end{figure*}

\begin{figure*}[t]
\centering
\includegraphics[width=\textwidth]{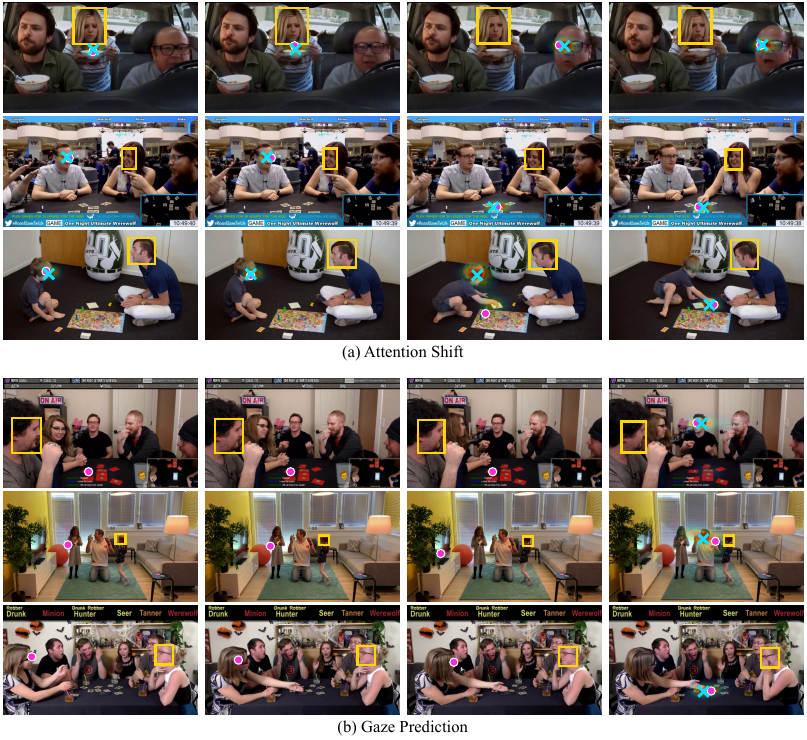}
\vspace{-7.5mm}
\caption{Qualitative results of (a) attention shifts and (b) gaze prediction. Markers follow~\cref{fig:supp_qual_gaze}. In (b), the first three frames are observed, and the last frame shows the predicted future gaze.}
\label{fig:supp_qual_dynamics}
\end{figure*}

\paragraph{Gaze Visualization.}
\cref{fig:supp_qual_gaze} shows gaze localization of \textit{SocialDualis} on VAT, ChildPlay, and \textit{DualisBench}. As shown in~\cref{fig:supp_qual_dynamics} (a), the predicted gaze follows the attention of the person as it shifts from one target to another. In~\cref{fig:supp_qual_dynamics} (b), \textit{SocialDualis} anticipates where attention moves after a social cue, toward the acting participant (AC, top two rows) and toward the action or its target (AF, bottom row).

\begin{figure*}[t]
\centering
\includegraphics[width=\textwidth]{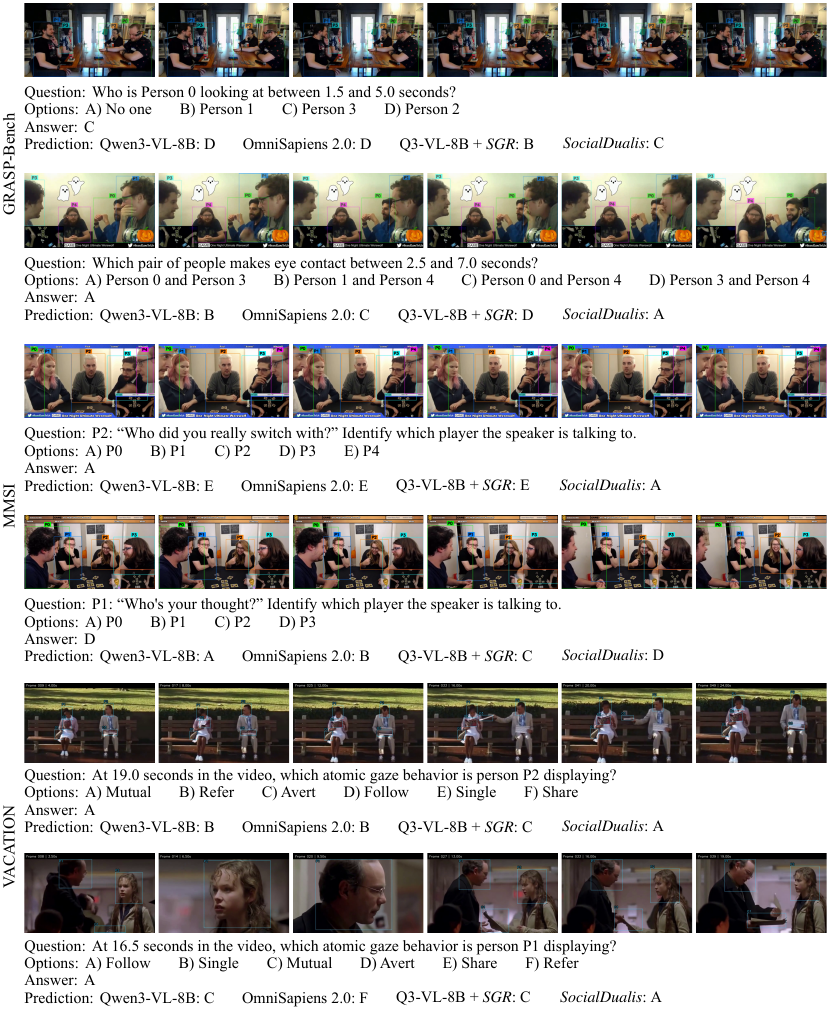}
\vspace{-9mm}
\caption{Qualitative results of gaze-related social QA on GRASP-Bench, MMSI, and VACATION.}
\label{fig:supp_qual_qa}
\end{figure*}

\begin{figure*}[t]
\centering
\includegraphics[width=0.98\textwidth]{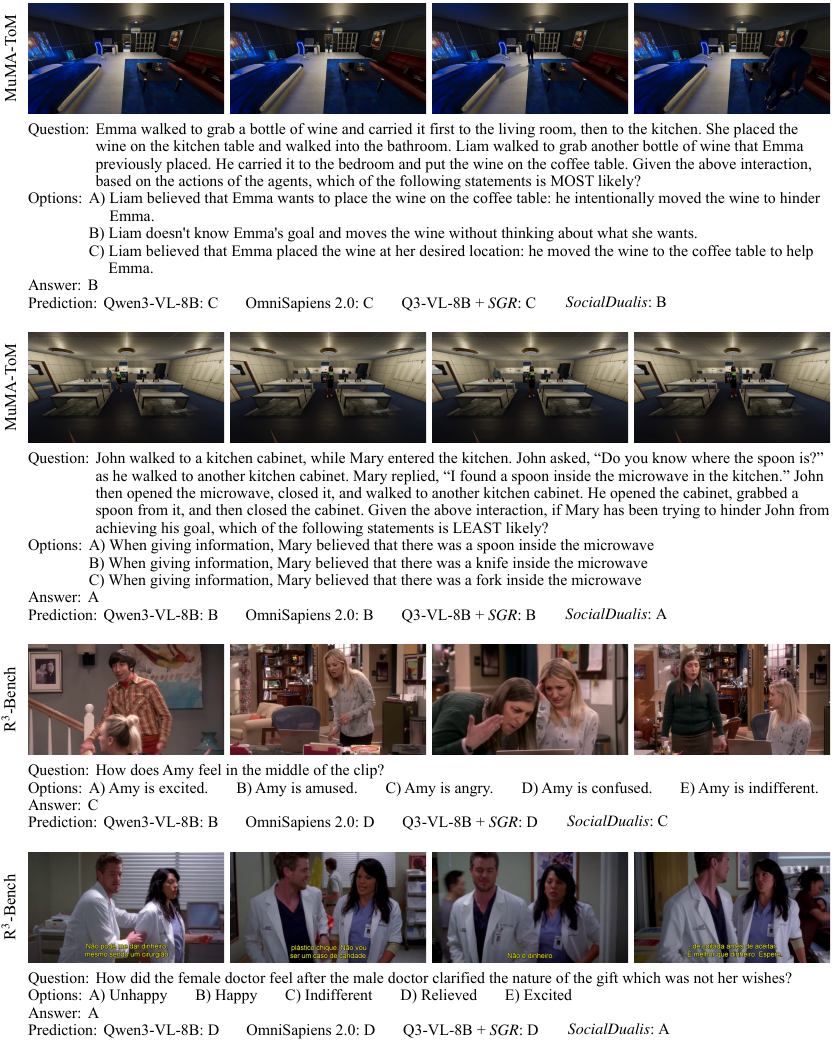}
\vspace{-5mm}
\caption{Qualitative results of general social QA on MuMA-ToM and R$^3$-Bench.}
\label{fig:supp_qual_qa_general}
\end{figure*}

\begin{figure*}[t]
\centering
\includegraphics[width=0.98\textwidth]{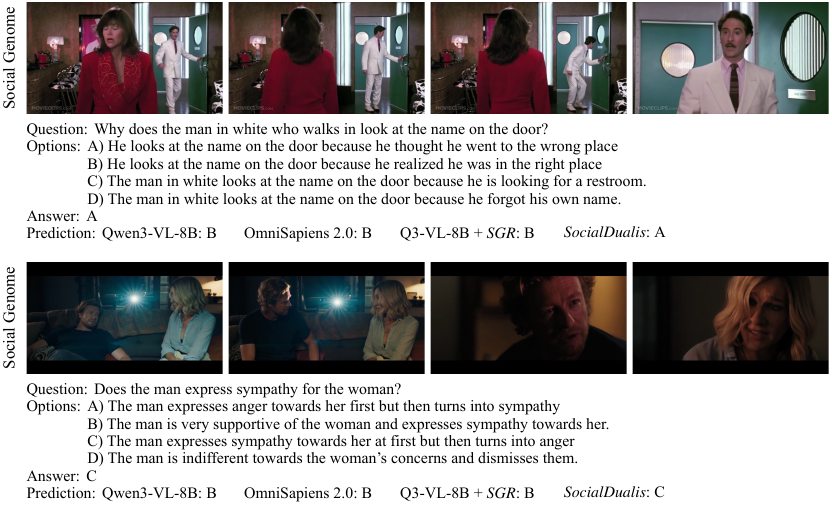}
\vspace{-5mm}
\caption{Qualitative results of general social QA on Social Genome.}
\label{fig:supp_qual_genome}
\end{figure*}

\paragraph{Social QA.}
\cref{fig:supp_qual_qa} shows gaze-related questions from GRASP-Bench, MMSI, and VACATION, and \cref{fig:supp_qual_qa_general,fig:supp_qual_genome} show general social reasoning questions from MuMA-ToM, R$^3$-Bench, and Social Genome, together with the answers of Qwen3-VL-8B, OmniSapiens 2.0, Q3-VL-8B + \textit{SGR}, and \textit{SocialDualis}.

\section{Discussion}
\label{supp:discussion}
\subsection{Broader Impact}
\label{supp:broader_impact}
Modeling where people look and how their attention evolves can support socially aware systems, such as assistive technologies, human--robot collaboration, and the analysis of group interactions. Since gaze can reveal personal interests and intentions, such applications should take privacy into account.

Gaze plays a central role in social interactions, as it reveals where each person directs attention and conveys interest, intention, and turn-taking. We therefore focus on gaze as the dense nonverbal cue connected to social reasoning. However, social interactions also involve other nonverbal signals, such as gestures~\cite{cao2025socialgesture}, facial expressions, and body posture, which \textit{SocialDualis} does not model explicitly. These signals often interact with gaze, for example, when a pointing gesture redirects the attention of others. Extending the dual-representation framework to jointly model these cues and their interplay with gaze is a promising direction toward a more complete understanding of social interactions.

\subsection{Failure Cases}
\label{supp:failure_cases}
\begin{figure*}[t]
\centering
\includegraphics[width=\textwidth]{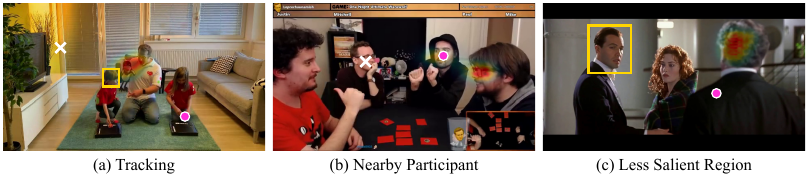}
\vspace{-7.5mm}
\caption{Representative failure cases of \textit{SocialDualis}. Heatmaps show the predicted gaze, magenta circles the ground-truth gaze, yellow boxes the person whose gaze is estimated, and white crosses the initial head anchor.}
\label{fig:supp_failure}
\end{figure*}

We observe three main failure modes: (\lowercase\expandafter{\romannumeral1}) since \textit{SocialDualis} follows each person from only the initial head anchor, its estimates can degrade when the person is not reliably tracked over time, for example, after large movements, as shown in~\cref{fig:supp_failure} (a); (\lowercase\expandafter{\romannumeral2}) when attention is maintained after a social cue, the predicted heatmap occasionally extends to a nearby participant, moving its peak away from the current target although the target remains covered, as shown in~\cref{fig:supp_failure} (b); and (\lowercase\expandafter{\romannumeral3}) when attention moves from the head to a less salient region of the same person, such as the torso, the estimate may remain on the head, as shown in~\cref{fig:supp_failure} (c).

\clearpage
\newpage

\end{document}